\documentclass[11pt]{article}

\usepackage[final]{acl}

\usepackage{times}
\usepackage{latexsym}

\usepackage[T1]{fontenc}

\usepackage[utf8]{inputenc}

\usepackage{microtype}

\usepackage{inconsolata}

\usepackage{graphicx}
\usepackage{amsmath}
\usepackage{amssymb}
\usepackage{tcolorbox}
\usepackage{gensymb}
\usepackage{pifont}

\usepackage{xcolor}
\definecolor{babyblue}{HTML}{82BFF1}
\usepackage{listings}

\title{GubRAG: Graph-Unified Bridge for Retrieval-Augmented Generation in Process Industry Settings}

\author{
  \textbf{Zahra Bayramli},
  \textbf{Elvin Mammadov},
  \textbf{Ilhama Novruzova},
  \textbf{Kamila Aliyeva},
  \textbf{Mirakram Aghalarov}
\\
  SOCAR Tech
\\
}

\begin{document}
\maketitle
\begin{abstract}
Domain-specific chatbot applications have gained popularity since Retrieval-Augmented Generation (RAG) has enabled effective question answering over proprietary corpora. However, standard RAG struggles with queries requiring structured knowledge retrieval, such as traversing equipment hierarchies, identifying asset connections, or aggregating specifications across process streams. We present GubRAG, a hierarchical retrieval architecture that integrates a domain-specific knowledge graph as both a structured retrieval source and a search filter. We compare static and dynamic agentic workflows across four open-weight large language models. On GuBench, a benchmark of expert-validated question–answer pairs spanning five query categories, GubRAG achieves 91.7\% overall accuracy with hierarchical hybrid retrieval contributing 23.4 percentage points on top of knowledge graph-integrated RAG.  We additionally contribute a lightweight document processing pipeline with customized table extraction at significantly lower computational overhead. Our findings highlight that bridging structured knowledge graphs with RAG is highly beneficial for engineer-facing question answering in process industry settings.
\end{abstract}

\section{Introduction}
\label{sec:introduction}
Large language models \citep{achiam2023gpt, team2023gemini, grattafiori2024llama} demonstrate strong performance on general-purpose question answering (QA) \citep{minaee2024large}, yet struggle with domain-specific queries requiring precise factual grounding in proprietary technical documents \citep{ogundare2023industrial}. Retrieval-Augmented Generation (RAG) \citep{lewis2020retrieval} has become the standard approach for knowledge-intensive tasks \citep{gao2023retrieval}, but in chemical process industry settings, where engineers query thousands of heterogeneous documents, standard RAG pipelines face fundamental limitations that generic retrieval cannot resolve.

Knowledge graph-integrated retrieval \citep{edge2024local, sarmah2024hybridrag, guo-etal-2025-lightrag} has shown that combining graph traversal with vector search outperforms either approach alone. Several systems apply RAG to industrial domains, including P\&ID QA \citep{gupta2025pidqa, alimin2026graphrag}, manufacturing document QA \citep{knollmeyer2025document}, and maintenance chatbots \citep{zhang2025knowledge}. Yet no existing work combines KG-augmented retrieval with a per-category analysis of where structured graph traversal outperforms semantic search for industrial engineer QA.
\begin{figure*}[t]
  \centering
  \includegraphics[width=\textwidth]{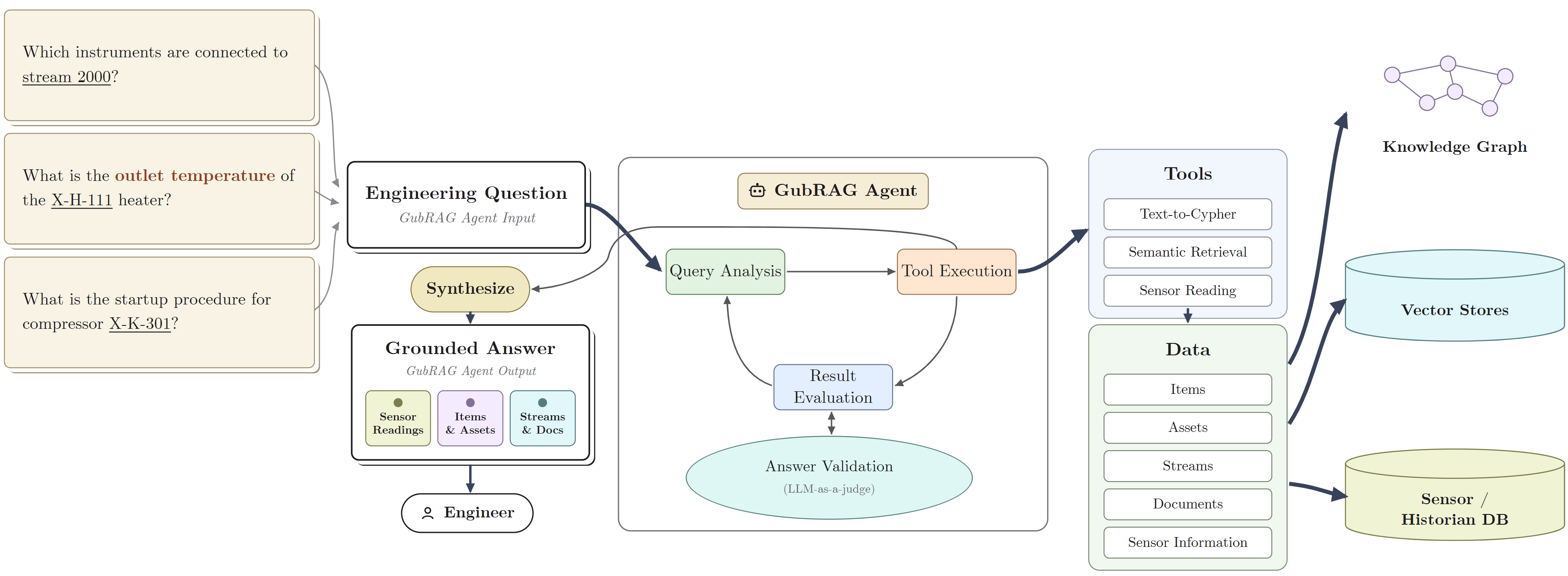}
  \caption{Overall GubRAG architecture (identifiers anonymized). Engineering questions enter the agent, which iteratively analyzes the query, selects and executes tools (Text-to-Cypher, semantic retrieval, sensor reading), evaluates results, and validates the answer via LLM-as-a-judge before returning the response to the user.}
  \label{fig:overall_framework}
\end{figure*}

In this paper, we propose an end-to-end QA framework (Figure~\ref{fig:overall_framework}) and an evaluation benchmark for chemical process industry settings to address these gaps. Our contributions are:
\begin{itemize}
\item \textbf{GubRAG} (Graph-Unified 
Bridge for Retrieval-Augmented Generation): We propose a hierarchical retrieval architecture using a domain-specific knowledge graph as both a structured retrieval source and a filter that constrains semantic search. We demonstrate that knowledge graph and sensor database integration contributes 41.3pp, while hierarchical hybrid retrieval contributes a further 23.4pp, yielding 91.7\% overall accuracy. 

\item \textbf{GuBench}: We introduce an empirical characterization of engineer query types identifying five distinct categories, with 200 anonymized expert-validated question--answer pairs released publicly out of 300.

\item \textbf{Efficient document processing}: We develop a document processing pipeline with customized table extraction that achieves comparable extraction quality to resource-intensive alternatives at significantly lower computational overhead.
\end{itemize}

\section{Related Work}

\paragraph{KG-augmented RAG}
GraphRAG \citep{edge2024local} extracts entity-relationship graphs from source documents using an LLM and aggregates partial answers via map-reduce at query time. LightRAG \citep{guo-etal-2025-lightrag} incorporates graph structures directly into the indexing process with significant cost advantages. HybridRAG \citep{sarmah2024hybridrag} shows that fusing graph-based and vector-based retrieval outperforms either alone. However, these methods rely on expensive LLM-based entity extraction over the full corpus. Our work uses a pre-constructed domain-specific knowledge graph, enabling direct traversal over known engineering relationships without redundant extraction.

\paragraph{KG in industrial settings}
Knowledge graphs have been increasingly adopted in industrial domains, though with varying retrieval strategies. \citet{wang2024ids} propose a method for constructing equipment maintenance knowledge graphs within an industrial dataspace framework, modeling causal relationships between faults. \citet{stavropoulou2024digital} explore the intersection of digital twins and knowledge graphs for intelligent manufacturing, demonstrating how graph-structured representations can support reasoning over operational data. \citet{wan2025empowering} propose a hybrid KG-vector RAG for smart manufacturing QA but apply retrieval uniformly without analyzing which query types benefit from structured versus unstructured retrieval. \citet{jiang2025process} build a dual-layer GraphRAG for reservoir engineering. \citet{zhang2025knowledge} combine rule-based and LLM-driven KG construction for maintenance, while Document GraphRAG \citep{knollmeyer2025document} shows that preserving hierarchical document structure benefits multi-hop queries. Concurrent work on ProcuRAG \citep{anonymous2026procurag} addresses confidential procurement QA with hybrid retrieval and multi-path routing. Nevertheless, none provides a per-query-type evaluation of where structured retrieval outperforms standard approaches specifically in chemical process industry settings.

\paragraph{Agentic orchestration and query routing}
Adaptive-RAG \citep{jeong2024adaptive} trains a classifier to route queries by complexity, while Self-RAG \citep{asai2024self} introduces reflection tokens for on-demand retrieval. Graph-based workflow frameworks outperform monolithic prompting in production settings \citep{park2025practical}, and reflection-based guardrails can further improve accuracy by recovering from common LLM errors \citep{shrimal2024marco}. In industrial domains specifically, \citet{rayfield2025react} apply ReAct-style agents to IoT sensor data access, though targeting sensor querying rather than document-grounded QA. These approaches route based on generic query complexity, conversational state, or task type. GubRAG addresses this gap by coupling workflow-based orchestration with a domain-specific knowledge graph. 

\section{Methodology}
\subsection{Data Source and KG}
\label{sec:method_kg}
\begin{figure}[t]
  \includegraphics[width=\columnwidth]{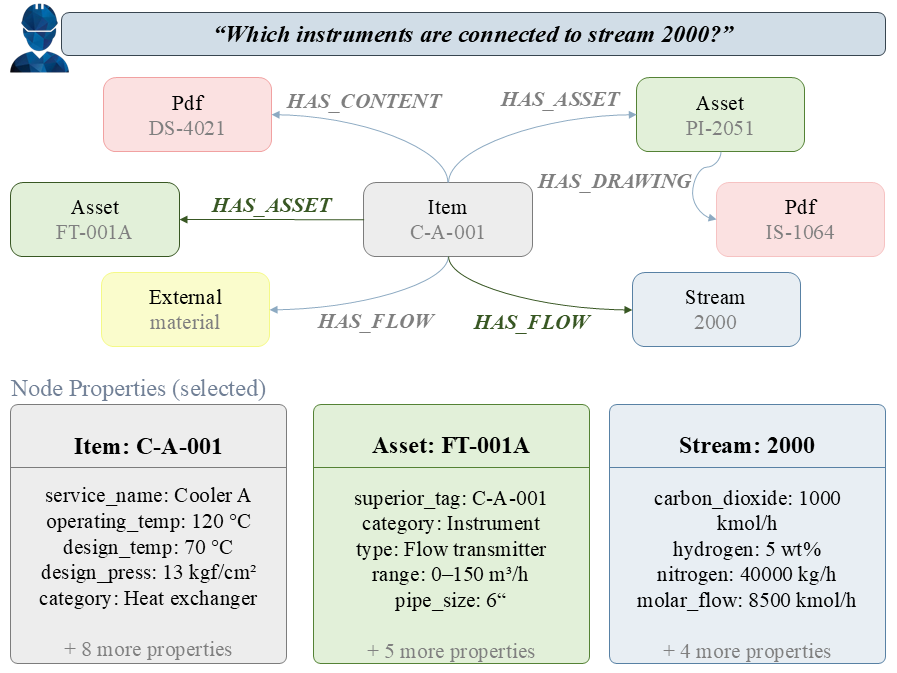}
  \caption{A snapshot of the GubRAG knowledge graph 
    (identifiers anonymized), illustrating the five node types 
    and four relationship types. }
  \label{fig:kg_structure}
\end{figure}

The document corpus was collected from a large-scale chemical processing facility, comprising 16,705 technical documents in mixed formats: equipment datasheets, operating procedures, piping and instrumentation diagrams (P\&IDs), process flow diagrams (PFDs), maintenance records, and isometric drawings. In addition to unstructured PDF documents, structured data was extracted from engineering specification registers, equipment databases, and a relational database storing historical sensor readings.

Rather than relying on automated entity extraction as in GraphRAG \citep{edge2024local}, we constructed a domain-specific knowledge graph directly from the existing structured data sources and stored it in Neo4j\footnote{\url{https://neo4j.com}}, a property graph database that supports Cypher as its query language. The relationships between plant assets, process streams, and technical documents are explicitly recorded in specification registers rather than being latent patterns to be discovered. 

Figure~\ref{fig:kg_structure} illustrates a snapshot of the knowledge graph. The graph encodes five node types (Item, Asset, Stream, Pdf, and ExternalMaterial) connected by four relationship types, with each node carrying domain-specific properties such as operating parameters, equipment specifications, and document metadata. Full schema details are provided in Appendix~\ref{sec:appendix_kg}. The system additionally supports automatic entity localization on P\&ID and PFD diagrams (see Appendix~\ref{sec:appendix_image_retriever}).

\subsection{Information Extraction}
\label{sec:ocr}
For document layout analysis and text extraction, we adopt the MinerU \citep{wang2024mineru} pipeline, which provides layout detection for identifying text blocks, figures, and tables within PDF pages. However, existing table extraction methods struggle with complex industrial tables containing merged cells, multi-level headers, and mixed engineering units. Additionally, MinerU's memory consumption scales poorly with document length, causing failures on documents exceeding 1,000 pages.

To address these limitations, we developed a custom table extraction algorithm. First, an RT-DETR-based \citep{zhao2024detrs} cell detection model (via PaddleX\footnote{\url{https://github.com/PaddlePaddle/PaddleX}}) produces cell bounding boxes $\mathcal{B} = \{b_1, \dots, b_n\}$. Second, a merged cell filtering step discards inner boxes contained within larger outer boundaries using an area ratio threshold $\alpha = 1.05$, yielding $\mathcal{B}' \subseteq \mathcal{B}$. Third, rows and columns are assigned geometrically by identifying which cells share vertical or horizontal extents, with cells spanning $k > 1$ columns duplicated to preserve grid alignment. Finally, PaddleOCR \citep{du2020pp} is applied to each cell crop, and the recognized text is assembled into a structured table in row-major order. Our pipeline achieves comparable extraction quality to Chandra \citep{paruchuri2026chandra} at 10$\times$ faster processing and 9$\times$ less GPU memory, with full results including cell-level F1 and TEDS evaluation on OmniDocBench \citep{ouyang2025omnidocbench} provided in Appendix~\ref{sec:appendix_ocr}.

\subsection{Retrieval Strategies}
We implement and compare two retrieval strategies, 
both integrating the knowledge graph described in 
Section~\ref{sec:method_kg}. Given a user query 
$q$, the system produces an answer $a$ by 
retrieving relevant context $C$ from one or more 
sources: the knowledge graph $\mathcal{G}$, the 
vector store $\mathcal{V}$, or the sensor database 
$\mathcal{D}$.

\subsubsection{Knowledge Graph-Enhanced RAG}
This strategy combines knowledge graph traversal 
with standard vector retrieval. For structured 
queries, we implement a text-to-Cypher approach 
\citep{hornsteiner2024real, 
ozsoy-etal-2025-text2cypher} in which an LLM 
translates the user query $q$ into a Cypher query 
$c = \text{LLM}(q, \mathcal{S})$, where 
$\mathcal{S}$ denotes the graph schema provided 
as context (prompt details in 
Appendix~\ref{sec:prompt_cypher}). The generated query $c$ is executed 
against $\mathcal{G}$ to obtain structured results 
$C_{\mathcal{G}}$. When the query requires 
information beyond what is stored in the graph, 
documents identified through KG connections are 
used to filter the vector search space: rather 
than retrieving from the full corpus $\mathcal{V}$, 
the system retrieves only from the subset 
$\mathcal{V}' \subseteq \mathcal{V}$ corresponding 
to documents linked to the relevant entities in 
$\mathcal{G}$, yielding context 
$C_{\mathcal{V}'} = \text{Retrieve}(q, 
\mathcal{V}')$. The final context 
$C = C_{\mathcal{G}} \cup C_{\mathcal{V}'}$ is 
passed to the LLM for answer generation. The answer generation prompt is provided in Appendix~\ref{sec:prompt_rag}.

\subsubsection{Hierarchical Retrieval with Knowledge Graph Integration}

Extending the previous strategy, we replace single-stage vector retrieval with hierarchical search \citep{elchafei2026h}. At each granularity level, dense (semantic) and sparse (BM25) retrieval are combined using Reciprocal Rank Fusion (RRF) \citep{cormack2009reciprocal}. Each document is indexed at two levels: sections and smaller chunks within sections, stored in separate indices $\mathcal{V}_{\text{chunk}}$ and $\mathcal{V}_{\text{section}}$. Retrieval proceeds in two stages: the top-$k$ chunks are retrieved first via RRF-fused hybrid search, then their parent sections are returned to provide broader context. KG-based document filtering is applied prior to both stages. This full configuration constitutes the GubRAG system evaluated in Section~\ref{sec:experimental_results}.

\subsection{Agentic Workflow Design}
To build an agentic workflow, we implement LangGraph\footnote{\url{https://github.com/langchain-ai/langgraph}}, which is a graph-based agent orchestration framework. We evaluate two workflow strategies. 
\subsubsection{Static Workflow} 
In this approach, the workflow is defined as a fixed graph $W = (N, E)$ where $N$ is the set of processing nodes and $E$ the set of directed edges between them. The user query $q$ first undergoes query reconstruction and coreference resolution, producing a refined query $q' = f_{\text{refine}}(q, H)$ based on the chat history $H$. Similar query refinement techniques have been shown to improve retrieval quality in RAG systems \citep{chan2024rq}. The refined query $q'$ is then used for Cypher query generation and execution against $\mathcal{G}$. If the generated Cypher query yields empty or erroneous results, a fallback edge redirects $q'$ to semantic retrieval over $\mathcal{V}$. Similarly, if the context retrieved from $\mathcal{G}$ does not satisfy the user request, the workflow activates a secondary fallback to $\mathcal{V}$. The workflow also includes decision nodes $n_d \in N$ at which an LLM selects the next edge $e \in E$ based on instructions and accumulated results from preceding nodes.

\subsubsection{Dynamic Workflow}
In contrast, the dynamic workflow follows the ReAct \citep{yao2022react} architecture. At each step $t$, the agent produces a reasoning trace $\tau_t$, selects an action $a_t \in \mathcal{A} = \{\texttt{CypherQuery}, \texttt{VectorSearch}, \texttt{DatabaseQuery}\}$, executes it, and observes the result $o_t$. \texttt{CypherQuery} traverses entity relationships in the Neo4j knowledge graph, while \texttt{DatabaseQuery} executes a fixed SQL template against the sensor historian database, with the LLM extracting the relevant sensor tag names and time interval from the user query to populate the template parameters (see Appendix~\ref{sec:appendix_qa}). The cycle $(\tau_t, a_t, o_t)$ repeats until the agent determines a sufficient answer has been obtained. In both workflows, before returning the final answer $\hat{a}$ to the user, we incorporate an LLM-as-a-judge mechanism \citep{li-etal-2025-generation}: a reasoning-capable LLM evaluates the accumulated observations $\{o_1, \dots, o_T\}$ and the generated answer $\hat{a}$ to detect possible hallucinations (calibration details in Appendix~\ref{sec:appendix_judge}).

\subsection{Dataset Construction}
\label{sec:method_dataset}
To evaluate our system, we constructed a benchmark dataset, GuBench, of 300 question--answer pairs collected from engineers at the facility. The collection followed two phases: first, 100 questions were gathered from real usage during a pilot deployment of the chatbot; second, 200 additional questions were collected from domain engineers to ensure sufficient coverage of all query categories. We release an anonymized subset of 200 question--answer pairs from GuBench (see Appendix~\ref{sec:appendix_qa} for samples). The remaining 100 pairs contain equipment-specific identifiers and process details that could not be sufficiently anonymized without altering the query structure, and are therefore excluded from the public release due to confidentiality constraints.

Each question was assigned to one of five categories based on the nature of the information required to answer it:
\textbf{Items \& Assets} (properties of equipment and instruments recorded in specification registers and equipment databases, e.g., design pressure, asset type);
\textbf{Documents} (content residing in technical PDF documents such as datasheets and operating procedures);
\textbf{Streams} (process stream compositions and flow properties from engineering heat and material balances);
\textbf{Sensor Readings} (historical or real-time measurements, e.g., temperature, pressure, and flow rate, stored in the relational historian database); and
\textbf{Processes \& Troubleshooting} (procedural information from unstructured documents such as operating manuals and troubleshooting guides). The dataset contains 83 Items \& Assets, 48 Documents, 52 Streams, 46 Sensor Readings, and 71 Processes \& Troubleshooting questions.

\section{Experimental Setup}
\label{sec:experimental_setup}
\paragraph{Models}
Experiments were conducted using on-premise deployments of four models: Qwen3-14B \citep{yang2025qwen3}, Llama-3.3-70B \citep{grattafiori2024llama}, DeepSeek-V3 \citep{liu2024deepseek}, and GPT-OSS-120B \citep{agarwal2025gpt}. All models were hosted on local infrastructure due to organizational data governance constraints; deployment details and production experience are provided in Appendix~\ref{sec:appendix_deployment}.

\paragraph{Evaluation} 
 All experiments use the complete GuBench dataset (300 pairs) described in Section~\ref{sec:method_dataset}. Two domain engineers independently scored each system output on a three-point scale: fully correct (2), partially correct (1), or incorrect (0), by comparing against the gold-standard answer. Disagreements were resolved through discussion (Cohen's $\kappa$ = 0.81 before resolution). We report strict accuracy (proportion of fully correct answers). All models use temperature 0.02 to minimize stochastic variance.
\begin{figure}[t]
  \includegraphics[width=\columnwidth]{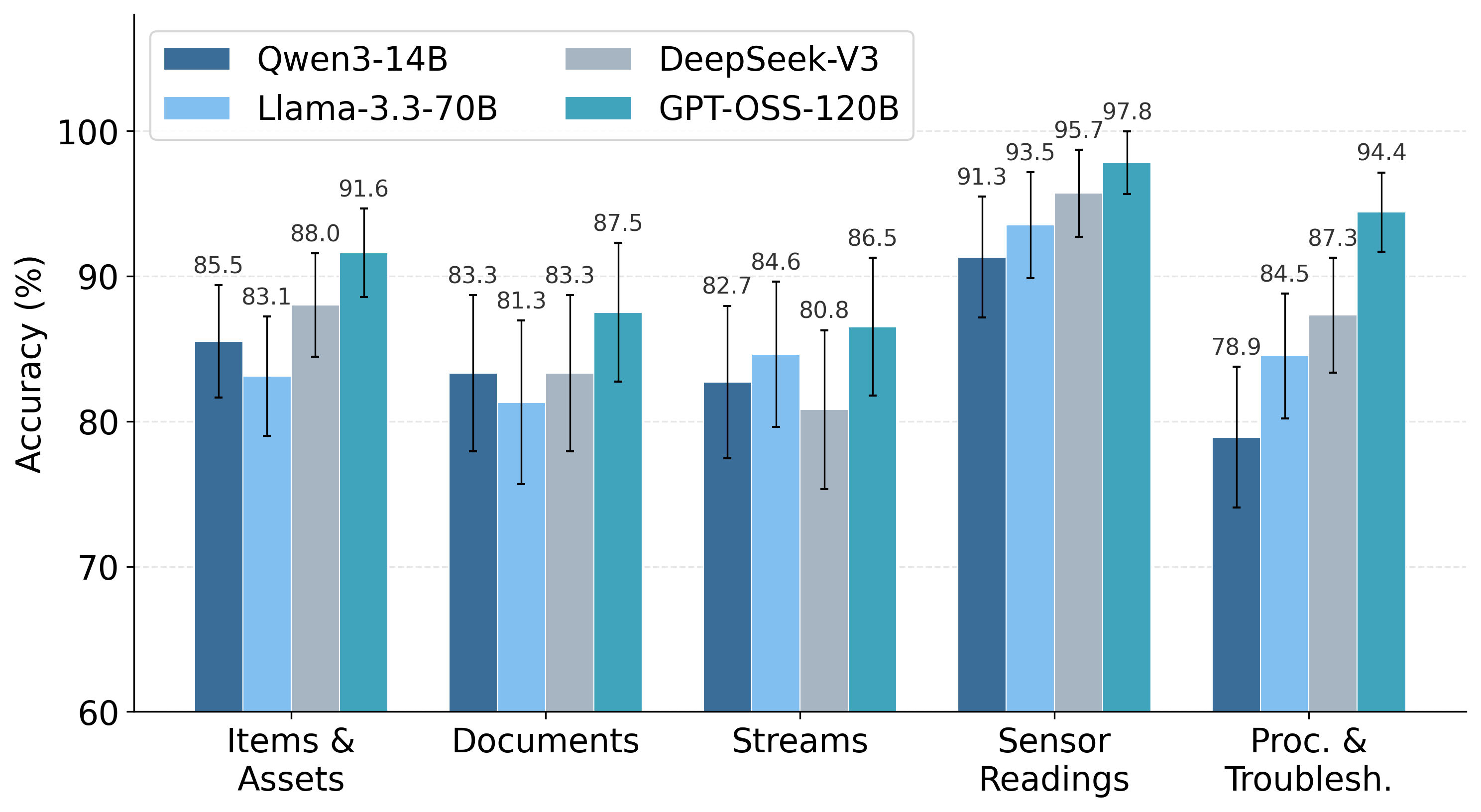}
  \caption{Model comparison across GuBench categories using GubRAG framework with dynamic workflow. Error bars indicate standard error of the mean.}
  \label{fig:result_acc}
\end{figure}
\section{Results}
\label{sec:experimental_results}
We evaluate GubRAG along three axes: model comparison (Section~\ref{sec:model_results}), retrieval strategy comparison (Section~\ref{sec:retrieval_results}), and agentic workflow comparison (Section~\ref{sec:workflow_results}). Additionally, we compare it against LightRAG on a controlled 100-document subset (Section~\ref{sec:lightrag_results}).

\begin{table}[t]
\centering
\resizebox{\columnwidth}{!}{%
\begin{tabular}{l|cc|cc}
\hline
\textbf{Model} & 
\multicolumn{2}{c|}{\textbf{TTFT (s)}} & 
\multicolumn{2}{c}{\textbf{Full Response (s)}} \\
& Mean & P95 & Mean & P95 \\
\hline
Qwen3-14B & 0.12 & 0.25 & 3.2 & 5.8 \\
Llama-3.3-70B & 1.36 & 2.14 & 32.5 & 53.1 \\
DeepSeek-V3 & 1.21 & 1.98 & 36.3 & 60.1 \\
GPT-OSS-120B & 0.28 & 0.51 & 12.3 & 19.6 \\
\hline
\end{tabular}
}
\caption{Time to first token (TTFT) and full 
response latency per query across four 
on-premise LLMs with dynamic workflow.}
\label{tab:result_latency}
\end{table}
\begin{table*}[t]
  \centering
  \small
  \begin{tabular}{lccccc|cc}
    \hline
    \textbf{Strategy} & 
    \textbf{Items \&} & 
    \textbf{Docs} & 
    \textbf{Streams} & 
    \textbf{Sensor} & 
    \textbf{Proc. \&} & 
    \textbf{Overall} &
    \textbf{Latency} \\
    & \textbf{Assets} & & & 
    \textbf{Read.} & 
    \textbf{Troubl.} & 
    \textbf{Acc. (\%)} & 
    \textbf{(s)} \\
    & n=83 & n=48 & 
    n=52 & n=46 & 
    n=71 & & \\
    \hline
    Standard RAG & 
    36.1$\pm$5.3 & 25.0$\pm$6.2 & 7.7$\pm$3.7 & 0.0 & 49.3$\pm$5.9 & 27.0$\pm$2.6 & 2.4 \\
    KG + Standard RAG & 
    66.3$\pm$5.2 & 66.7$\pm$6.8 & 61.5$\pm$6.7 & 91.3$\pm$4.2 & 62.0$\pm$5.8 & 68.3$\pm$2.7 & 8.9 \\
    GubRAG (static) & 
    88.0$\pm$3.6 & 85.4$\pm$5.1 & 82.7$\pm$5.2 & 93.5$\pm$3.6 & 83.1$\pm$4.4 & 86.3$\pm$2.0 & 16.1 \\
    \textbf{GubRAG (dynamic)} & 
    \textbf{91.6$\pm$3.1} & 
    \textbf{87.5$\pm$4.8} & 
    \textbf{86.5$\pm$4.7} & 
    \textbf{97.8$\pm$2.2} & 
    \textbf{94.4$\pm$2.7} & 
    \textbf{91.7$\pm$1.6} & 
    \textbf{12.3} \\
    \hline
  \end{tabular}
  \caption{Accuracy (\%) $\pm$ SEM and mean latency (s) across retrieval strategies using GPT-OSS-120B. Sample sizes (n) per category are shown in the header.}
  \label{tab:results_retrieval}
\end{table*}
\subsection{Model Comparison}
\label{sec:model_results}
Figure~\ref{fig:result_acc} compares accuracy across all four on-premise LLMs using the GubRAG (KG + Hierarchical RAG) strategy with the dynamic workflow (see Appendix~\ref{sec:appendix_static} for static workflow). GPT-OSS-120B achieves the highest overall accuracy at 91.7\%, followed by DeepSeek-V3 (87.0\%), Llama-3.3-70B (85.0\%) and Qwen3-14B (84.0\%).  Table~\ref{tab:result_latency} reports the latency tradeoff: Qwen3-14B responds in 3.2s on average compared to 12.3s for GPT-OSS-120B, a 3.8$\times$ slowdown for a 7.7pp accuracy gain. Time to first token (TTFT) remains under 0.3s for both Qwen3-14B and GPT-OSS-120B, ensuring responsive user experience even when full generation takes longer. Notably, despite its larger parameter count, DeepSeek-V3 achieves similar latency to Llama-3.3-70B due to its mixture-of-experts architecture, which activates only a subset of parameters per query \citep{shazeer2017outrageously}. The high P95 values for Llama-3.3-70B (53.1s) and DeepSeek-V3 (60.1s) stem from their higher per-call inference time compounded across 3--5 ReAct reasoning steps required for complex queries. GPT-OSS-120B maintains P95 under 20s despite similar reasoning depth, confirming that per-call inference speed drives tail latency.

\subsection{Retrieval Strategy Comparison}
\label{sec:retrieval_results}
Using GPT-OSS-120B, we compare three retrieval strategies in Table~\ref{tab:results_retrieval}, distinguishing two sources of improvement. \textit{Data access gains}: connecting the system to the KG and sensor historian raises accuracy from 27.0\% to 68.3\% (+41.3pp), with the largest gains on \textit{Sensor Readings} (+91.3pp) whose data exists only in the historian database, and \textit{Streams} (+53.8pp) whose values are spread across large tables that chunk-based vector retrieval handles poorly. \textit{Retrieval-method gains}: replacing single-stage vector search with hierarchical hybrid retrieval (GubRAG) further improves accuracy to 91.7\% (+23.4pp), as section-level retrieval captures semantic boundaries that fixed-size chunking misses. The GubRAG $>$ KG + Standard RAG $>$ Standard RAG ordering holds consistently across all four models (Appendix~\ref{sec:appendix_ablation}). Detailed error analysis is provided in 
Appendix~\ref{sec:appendix_errors}.

\subsection{Workflow Comparison}
\label{sec:workflow_results}
Table~\ref{tab:results_retrieval} also compares static and dynamic workflow strategies using GPT-OSS-120B with GubRAG. The dynamic workflow outperforms the static approach by 5.4pp overall (91.7\% vs 86.3\%). The static workflow follows a predefined pipeline designed for anticipated query patterns, using the LLM only at designated decision nodes. While reliable for well-structured queries, it lacks flexibility when queries fall outside predefined scenarios. The dynamic workflow compensates through reasoning, selecting tools based on intermediate results. This explains the remarkable gain on \textit{Proc. \& Troubleshooting} (+11.3pp), where query diversity is highest. In addition to higher accuracy, the dynamic workflow is approximately 1.3$\times$ faster on average (12.3s vs 16.1s) as the agent terminates once a sufficient answer is obtained rather than executing every step in the workflow.

\subsection{Comparison with LightRAG}
\label{sec:lightrag_results}
\begin{figure}[t]
  \centering
  \includegraphics[width=\columnwidth]{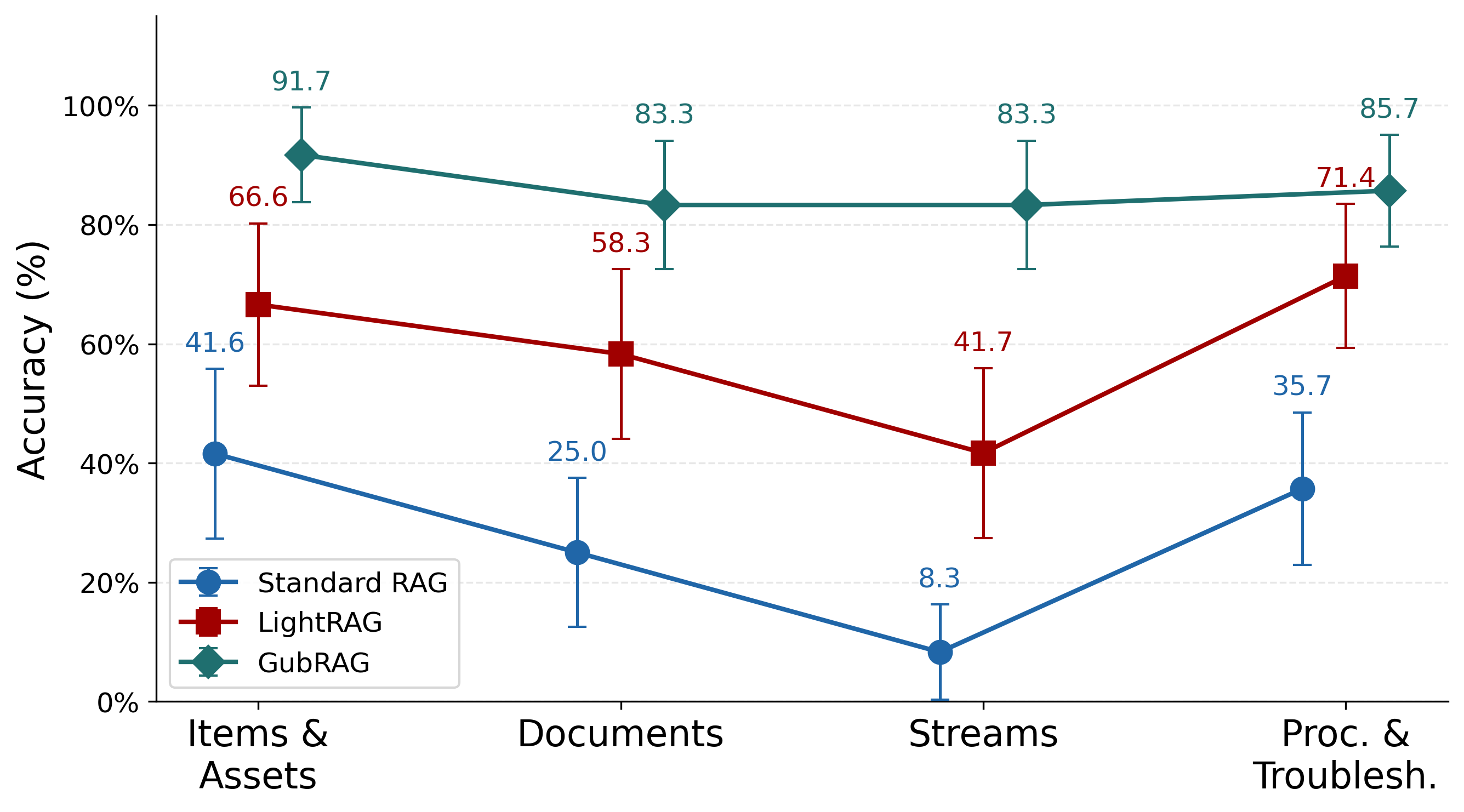}
  \caption{Strict accuracy (\%) on a 100-document subset ($\sim$10,000 pages, 50 questions). Error bars indicate standard error of the mean.}
  \label{fig:baseline_comparison}
\end{figure}

We evaluate LightRAG \citep{guo-etal-2025-lightrag} and standard RAG on a controlled subset of 100 documents ($\sim$10,000 pages). The 50 evaluation questions were drawn directly from GuBench, selecting only those whose source documents fall within this subset (12 Items \& Assets, 12 Documents, 12 Streams, and 14 Processes \& Troubleshooting questions). For a fair comparison, GubRAG was rebuilt using only the structured metadata and content of these 100 documents, without access to the broader facility database, ensuring all three systems access equivalent source material. LightRAG uses GPT-OSS-120B for both KG construction and querying. Sensor Readings are excluded as they require historian database access unavailable to LightRAG. LightRAG required approximately 8 hours of LLM-based entity extraction for this subset while GubRAG's pre-constructed KG avoids per-query extraction overhead. We acknowledge, however, that initial KG construction requires upfront engineering effort. As shown in Figure~\ref{fig:baseline_comparison}, GubRAG outperforms LightRAG by 26.5pp and standard RAG by 58.3pp on average.
\section{Conclusion}
In this paper, we presented GubRAG, a framework that couples a domain-specific knowledge graph with hierarchical search for chemical process engineering QA. On GuBench, GubRAG achieves 91.7\%, with 41.3pp gained from KG and sensor database integration enabling otherwise inaccessible query types, and a further 23.4pp from hierarchical hybrid retrieval. We further show that a dynamic agentic workflow outperforms a static pipeline while running 1.3$\times$ faster, and that our lightweight table-extraction pipeline achieves competitive extraction quality at significantly lower computational cost than heavier alternatives. Our results suggest that bridging structured knowledge graphs with RAG is beneficial for building decision-support QA systems in process industry settings.

\section*{Limitations}


\paragraph{Table interpretation}
A significant portion of the information in the document corpus resides in complex tables. Although our customized table extraction pipeline improves upon standard methods for merged cells and multi-level headers, two downstream challenges remain. First, standard text-based chunking fragments tabular rows across chunks and destroys row-column relationships, even when the table was correctly extracted. Second, even when the correct table is retrieved intact, the LLM can still select a value from a neighboring row rather than the intended cell which results in an answer generation error rather than an extraction error.

\paragraph{Single-facility evaluation}
All experiments were conducted on data from a single chemical processing facility. Generalizability to other plant types, document formats, or organizational structures remains unvalidated.

\section*{Ethical Considerations}

This work involves proprietary industrial data from a chemical processing facility. All released data has been anonymized by masking equipment identifiers, perturbing numerical values, and removing vendor-specific information. The system is designed as a decision-support tool for engineers and does not autonomously execute any plant operations. Engineers who contributed questions during the pilot deployment and benchmark construction did so as part of their regular duties with organizational approval.

\bibliography{custom,anthology-1,anthology-2}

\clearpage
\newpage

\appendix
\section{Appendix}
\label{sec:appendix}

\subsection{Knowledge Graph Schema}
\label{sec:appendix_kg}

Table~\ref{tab:kg_nodes} provides the complete 
node schema of the GubRAG knowledge graph and 
Table~\ref{tab:kg_rels} describes the 
relationship types. The graph was constructed 
from the facility's engineering specification 
registers, equipment databases, and document 
management systems. Not all properties are present for every node instance; property availability varies depending on the nature of the entity and the underlying 
data source.

\begin{table*}[t]
\centering
\small
\begin{tabular}{llp{9.5cm}}
\hline
\textbf{Node} & \textbf{Description} & 
\textbf{Key properties} \\
\hline
Item & Major process equipment & 
item\_no, service\_name, type, category, 
operating\_temp, design\_temp, design\_press, 
material\_shell, dimension\_i.d, weight\_dry \\
\hline
Asset & Instruments and devices & 
tag\_number, superior\_tag, asset\_category, 
asset\_type, asset\_class, max\_calib\_range, min\_calib\_range, 
max\_inst\_range, min\_inst\_range, alarm\_ll, 
alarm\_hh, pipe\_size \\
\hline
Stream & Process streams & 
stream\_id, components (carbon\_dioxide, 
hydrogen, nitrogen, etc.), molar\_flow, 
thermal\_cond, flowrate, density, pressure \\
\hline
Pdf & Technical documents & 
clean\_document (document name), 
document\_id (document path), description \\
\hline
ExternalMaterial & Input/output materials & 
name (air, gas, steam, etc.) \\
\hline
\end{tabular}
\caption{Node types and key properties 
in the GubRAG knowledge graph.}
\label{tab:kg_nodes}
\end{table*}

\begin{table*}[t]
\centering
\small
\begin{tabular}{lllp{8.25cm}}
\hline
\textbf{Relationship} & \textbf{From} & 
\textbf{To} & \textbf{Description} \\
\hline
HAS\_ASSET & Item & Asset & 
Connects equipment to its sub-components 
(instruments, devices). \\
HAS\_CONTENT & Item & Pdf & 
Links items to PDFs, matched via search 
index or specification registers. \\
HAS\_DRAWING & Asset & Pdf & 
Links piping-type assets to their 
isometric drawings. \\
HAS\_FLOW & Item/Stream/ & Item/Stream/ & 
Represents material flow between 
process entities. \\
& ExtMaterial & ExtMaterial & \\
\hline
\end{tabular}
\caption{Relationship types in the GubRAG 
knowledge graph.}
\label{tab:kg_rels}
\end{table*}

\subsection{Image Retriever for Entity Identification}
\label{sec:appendix_image_retriever}
\begin{figure}[h]
  \includegraphics[width=\columnwidth]{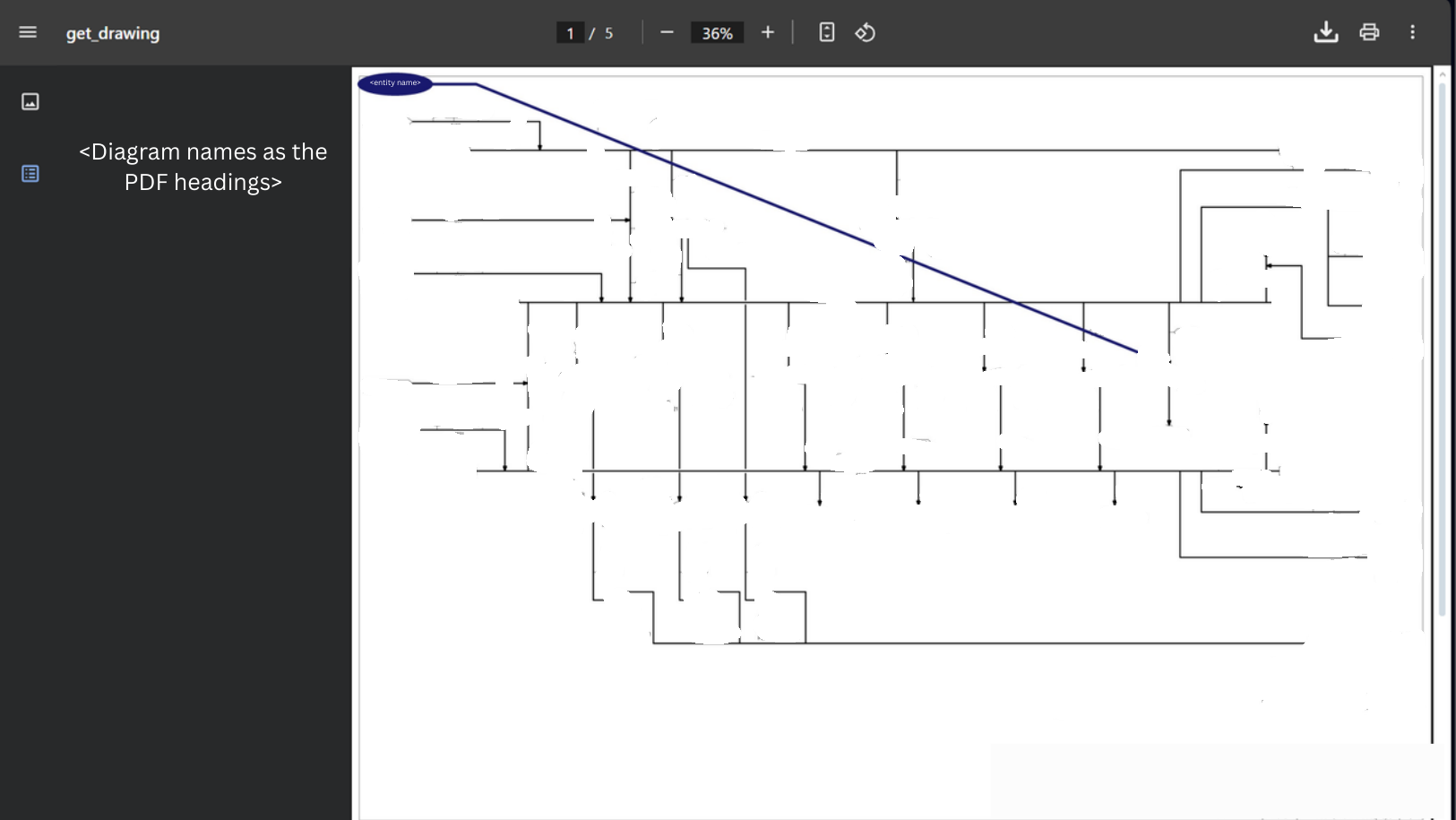}
  \caption{Example output of the image retriever: a specified entity tag is located and highlighted on the corresponding P\&ID diagram.}
  \label{fig:dwg_retriever}
\end{figure}

The system also includes a service that exposes an HTTP API for locating all engineering diagrams that contain a specified entity tag. Given a tag, the service identifies the relevant P\&ID or PFD diagrams, highlights the entity's location on each, and returns the annotated diagrams as a single PDF. The underlying data is derived from AutoCAD drawing files that have been converted into structured Excel representations. For each entity, the reference coordinates $(x, y)$ are extracted from these files and mapped into pixel space on the corresponding diagram. The resulting locations are marked on the output PDF, allowing the engineer to visually locate the entity within the full diagram (Figure~\ref{fig:dwg_retriever}).

\subsection{LLM-as-a-Judge Analysis}
\label{sec:appendix_judge}

The judge is Qwen3-14B which is chosen for low latency. It receives the query, all tool observations, and the draft answer, and flags claims unsupported by the observations. A flagged answer is regenerated once using the judge's rationale; if flagged again, it is returned with a verification caveat. The analysis below covers the dynamic workflow with GPT-OSS-120B.

Since flagged answers are regenerated, the judge's input differs from the returned answer. We therefore retrieved the 32 pre-regeneration answers from Langfuse traces and had the same two engineers score them blind to the judge's decisions ($\kappa=0.86$). The 268 passed answers were unchanged, so their existing scores apply. Table~\ref{tab:judge_analysis} reports two answer sets: \emph{Judged} combines the passed answers with the flagged answers before regeneration (the answers the judge evaluated), and \emph{Final} combines them with the flagged answers after regeneration (the answers returned to users, as reported in Table~\ref{tab:results_retrieval} and Appendix~\ref{sec:appendix_errors}). Treating non-correct answers as the positive class, the judge achieves a precision of 78.1\% (25/32), a recall of 69.4\% (25/36), and a false-flag rate of 2.7\% (7/264). Recall is higher for incorrect (17/22) than partial (8/14) answers, since the judge checks grounding but cannot detect missing information. Most misses (6 of 11) were incomplete answers caused by retrieval or KG gaps. Regeneration fixed 12 of the 25 flagged non-correct answers and degraded 1 of the 7 falsely flagged correct ones.

\begin{table}[h]
\centering
\resizebox{\columnwidth}{!}{%
\begin{tabular}{l|c|cc|cc}
\hline
& & \multicolumn{2}{c|}{\textbf{Flagged (n=32)}} & \multicolumn{2}{c}{\textbf{Total}} \\
\cline{3-6}
\textbf{Human score} & \textbf{Passed} & \textbf{Before} & \textbf{After} & \textbf{Judged} & \textbf{Final} \\
\hline
Correct (2)   & 257 & 7  & 18 & 264 & 275 \\
Partial (1)   & 6   & 8  & 5  & 14  & 11  \\
Incorrect (0) & 5   & 17 & 9  & 22 & 14  \\
\hline
\textbf{Total} & \textbf{268} & \textbf{32} & \textbf{32} & \textbf{300} & \textbf{300} \\
\hline
\end{tabular}
}
\caption{Human scores by judge decision. \emph{Before}/\emph{After}: flagged
answers before and after regeneration. \emph{Judged} = Passed + Before (the
answers the judge evaluated); \emph{Final} = Passed + After (the answers
returned to users, as reported in Table~\ref{tab:results_retrieval} and
Appendix~\ref{sec:appendix_errors}).}
\label{tab:judge_analysis}
\end{table}

\subsection{Question-Answer Examples}
\label{sec:appendix_qa}
Below are representative examples from the 
GuBench dataset across all query categories. 
Each example shows the engineer's question, 
the expert-validated gold answer, and the 
GubRAG system output. All identifiers are 
anonymized. We include both successful and 
unsuccessful responses. For Sensor Readings examples, answers are retrieved via the \texttt{DatabaseQuery} tool, which executes a fixed SQL template against the historian database rather than generating a query from scratch. The LLM extracts sensor tag names and the requested time interval from the user query to populate the template parameters. This differs from \texttt{CypherQuery}, where the full Cypher 
query is generated by the LLM based on the 
knowledge graph schema.
\vspace{4pt}

\begin{tcolorbox}[
    title=Items \& Assets \hfill \checkmark,
    colback=babyblue!10,
    colframe=babyblue!70,
    fonttitle=\bfseries\small,
    fontupper=\small,
    boxrule=0.4pt,
    top=4pt, bottom=4pt
]
\textbf{Q:} What is the outlet temperature of primary reformer?\\[2pt]
\textbf{Gold:} [MASKED\_INFORMATION] \degree C\\[2pt]
\textbf{GubRAG:} The outlet temperature for the primary reformer is [MASKED\_INFORMATION] \degree C, and must never exceed the design temperature of [MASKED\_INFORMATION] \degree C.
\end{tcolorbox}

\vspace{4pt}

\begin{tcolorbox}[
    title=Streams \hfill \checkmark,
    colback=babyblue!10,
    colframe=babyblue!70,
    fonttitle=\bfseries\small,
    fontupper=\small,
    boxrule=0.4pt,
    top=4pt, bottom=4pt
]
\textbf{Q:} What are the components of stream [MASKED\_STREAM\_NO]?\\[2pt]
\textbf{Gold:} Carbon Dioxide (CO\textsubscript{2}), Water (H\textsubscript{2}O), Hydrogen (H\textsubscript{2}), Nitrogen (N\textsubscript{2}), Methane (CH\textsubscript{4}), Carbon Monoxide (CO), Argon (Ar).
\\[2pt]
\textbf{GubRAG:} The components of the stream [MASKED\_STREAM\_NO] are Carbon Dioxide (CO\textsubscript{2}), Water (H\textsubscript{2}O), Hydrogen (H\textsubscript{2}), Nitrogen (N\textsubscript{2}), Methane (CH\textsubscript{4}), Carbon Monoxide (CO), and Argon (Ar).
\end{tcolorbox}

\vspace{4pt}
\begin{tcolorbox}[
    title=Streams \hfill \checkmark,
    colback=babyblue!10,
    colframe=babyblue!70,
    fonttitle=\bfseries\small,
    fontupper=\small,
    boxrule=0.4pt,
    top=4pt, bottom=4pt
]
\textbf{Q:} What are the input and output 
streams of [MASKED\_ITEM]?\\[2pt]
\textbf{Gold:} Input: [MASKED\_STREAM\_NO]; 
Output: [MASKED\_STREAM\_NO]\\[2pt]
\textbf{GubRAG:} The input stream of [MASKED\_ITEM]
is [MASKED\_STREAM\_NO] (520\,$^{\circ}$C, 
34\,kg/cm$^2$g, liquid phase, 
82,400\,kg/h). The output stream is [MASKED\_STREAM\_NO] (815\,$^{\circ}$C, 31\,kg/cm$^2$g, 
vapor phase, 96,100\,kg/h, 
CH$_4$ 7.1\%, H$_2$ 43.2\%, 
CO$_2$ 6.3\%, H$_2$O 37.4\%).
\end{tcolorbox}
\vspace{4pt}

\begin{tcolorbox}[
    title=Documents \hfill \checkmark,
    colback=babyblue!10,
    colframe=babyblue!70,
    fonttitle=\bfseries\small,
    fontupper=\small,
    boxrule=0.4pt,
    top=4pt, bottom=4pt
]
\textbf{Q:} Find the general arrangement document for [MASKED\_ITEM].\\[2pt]
\textbf{Gold:} [MASKED\_PATH\_ID]\_Rev.0-FOUNDATION - OVERALL - GENERAL ARRANGEMENT.pdf\\[2pt]
\textbf{GubRAG:} The following document is found:  [MASKED\_PATH\_ID]\_Rev.0-FOUNDATION - OVERALL - GENERAL ARRANGEMENT.pdf \\[2pt]
\end{tcolorbox}

\vspace{4pt}

\begin{tcolorbox}[
    title=Sensor Readings \hfill \checkmark,
    colback=babyblue!10,
    colframe=babyblue!70,
    fonttitle=\bfseries\small,
    fontupper=\small,
    boxrule=0.4pt,
    top=4pt, bottom=4pt
]
\textbf{Q:} Give me readings for [MASKED\_SENSOR\_1] and [MASKED\_SENSOR\_2] for the last 3 hours\\[2pt]
\textbf{Gold:} Sensor readings for the last 3 hours.

\smallskip
\textit{SQL Query Template:}
\begin{lstlisting}[
    basicstyle=\ttfamily\tiny,
    breaklines=true,
    breakatwhitespace=true,
    columns=flexible
]
SELECT
    date_trunc('minute', CAST(sampledatetime AS timestamp)) AS minute_ts,
    {tag_columns}
FROM {from_clause}
WHERE sampledatetime  >= timestamp '[MASKED_START_DATE]'
    AND sampledatetime <= timestamp '[MASKED_END_DATE]'
    AND tagname IN ([MASKED_TAG_FILTER])
GROUP BY date_trunc('minute', CAST(sampledatetime AS timestamp))
ORDER BY minute_ts
\end{lstlisting}

\smallskip
This template is applied to the extracted sensor names and time interval to retrieve sensor readings. \texttt{[MASKED\_START\_DATE]} and \texttt{[MASKED\_END\_DATE]} are generated by an LLM given the current timestamp in the prompt. Accuracy was verified manually by running the ground truth query on the database and comparing results.\\[2pt]
\textbf{GubRAG:} Retrieved sensor readings for [MASKED\_SENSOR\_1] and [MASKED\_SENSOR\_2] over the last 3 hours. The results are visualized in graphs.
\end{tcolorbox}

\vspace{4pt}

\begin{tcolorbox}[
    title=Proc. \& Troubleshooting 
    \hfill \checkmark,
    colback=babyblue!10,
    colframe=babyblue!70,
    fonttitle=\bfseries\small,
    fontupper=\small,
    boxrule=0.4pt,
    top=4pt, bottom=4pt
]
\textbf{Q:} What happens during STG startup?\\[2pt]
\textbf{Gold:} 
When the shaft speed exceeds 15\% of the rated speed (N~$>$~15\%), the turning motor is automatically stopped. Thus, the turning motor is only active while the STG speed is below 15\% and is shut off automatically once that threshold is reached.\\[2pt]
\textbf{GubRAG:} During STG startup, the turning motor operates while the shaft speed remains below 15\% of the rated speed. Once the shaft speed exceeds this threshold (N~$>$~15\%), the turning motor is automatically shut off. This ensures the turning motor is only engaged during the low-speed phase of startup.
\end{tcolorbox}
\vspace{4pt}

\begin{tcolorbox}[
    title=Proc. \& Troubleshooting 
    \hfill \checkmark,
    colback=babyblue!10,
    colframe=babyblue!70,
    fonttitle=\bfseries\small,
    fontupper=\small,
    boxrule=0.4pt,
    top=4pt, bottom=4pt
]
\textbf{Q:} There is high noise in granulator. What are the inspection procedures?\\[2pt]
\textbf{Gold:} High noise in the granulator is 
typically caused by mechanical looseness, product 
buildup, or abnormal spray nozzle behavior. Begin 
by inspecting [MASKED\_ITEM] - check the housing, 
lower section, and inspection door seals for loose 
bolts, wear, or damage. Examine the air-distribution 
plate and product flow path for caking or blockage. 
Verify that underpressure is maintained within the 
$-$5 to $-$20~mm~Hg range via [MASKED\_ASSET] - 
deviation from this range is a common source of 
noise. If a wash-out is scheduled, perform a 
top-down flush, inspect internals for caking, and 
conduct a spray-nozzle test with steam-condensate 
to confirm a uniform cone pattern from all nozzles. 
Replace or clean any nozzle showing irregular 
discharge. Ensure all doors remain secured during 
operation due to strong vacuum generated by 
[MASKED\_ASSET]. Document all findings and report 
accordingly.\\[2pt]
\textbf{GubRAG:} Inspect granulator [MASKED\_ITEM] in
sequence: (1) \textbf{Immediate on-site checks:} Examine
the housing (inside and outside), lower section,
inspection door seals, product flow path,
air-distribution plate, and spraying header for
damage, caking, wear, leaks, or loose bolts.
External items should be checked at least once per
shift; internals should be inspected during every
internal cleaning. (2) \textbf{Pre-startup after
wash-out:} Flush top-down, open doors, and visually
inspect internals and spray nozzles for
caking or blockage. Run a spray-nozzle test using
steam-condensate to verify a uniform cone pattern
from all nozzles; clean or replace any deviating
nozzle. Maintain underpressure at $-$5 to $-$20~mm~Hg
via [MASKED\_ASSET]. Keep doors secured — the scrubber
fan creates strong vacuum. (3) \textbf{Shutdown
inspection:} Complete a full wash of the granulation
section and visually inspect the granulator and
related equipment (screens, elevator, crusher feed
cooler, dedusting lines) for fouling or blockage.
(4) Report all findings.
\end{tcolorbox}

\subsection{Document Processing Performance}
\label{sec:appendix_ocr}
Table~\ref{tab:ocr_comparison} compares average processing time and GPU memory across three document understanding approaches --- Chandra \citep{paruchuri2026chandra}, DeepSeek-OCR \citep{wei2026deepseek}, and our custom pipeline --- on a representative subset of 100 pages from our corpus containing mixed text, figures, and complex tables. Extraction quality was assessed using cell-level F1, where our pipeline achieves 0.89 compared to 0.85 for Chandra and 0.79 for DeepSeek-OCR v2. Since our pipeline operates through explicit algorithmic steps rather than end-to-end neural inference, extraction errors can be identified and corrected programmatically, resulting in both higher accuracy and significantly lower processing time.
\begin{table}[h]
\centering
\small
\begin{tabular}{l|ccc}
\hline
\textbf{Method} & \textbf{Time/page} & 
\textbf{GPU Mem.} & \textbf{Cell F1} \\
& \textbf{(s)} & \textbf{(GB)} & \\
\hline
Chandra & 34.5 & 23 & 0.85 \\
DeepSeek-OCR v2 & 20.8 & 10 & 0.79 \\
\textit{Ours} & \textbf{3.2} & \textbf{2.6} & \textbf{0.89} \\
\hline
\end{tabular}
\caption{Average processing time, GPU memory, 
and cell-level F1 across document understanding 
methods on a subset of 100 pages from our 
corpus.}
\label{tab:ocr_comparison}
\end{table}

To further validate on an independent benchmark, we evaluated our pipeline on OmniDocBench \citep{ouyang2025omnidocbench}, a standard document parsing benchmark containing complex tables with merged cells and multi-level headers, using TEDS (Tree Edit Distance Similarity) as the metric. We compare against published scores from \citet{bevli2026falcon}.
\begin{table}[h]
\centering
\small
\begin{tabular}{l|c}
\hline
\textbf{Method} & \textbf{TEDS} $\uparrow$ \\
\hline
Chandra & 89.5 \\
DeepSeek-OCR v2 & 77.5 \\
\textit{Ours} & \textbf{86.3} \\
\hline
\end{tabular}
\caption{TEDS scores on OmniDocBench 
\citep{ouyang2025omnidocbench}. Chandra and 
DeepSeek-OCR v2 scores are from 
\citet{bevli2026falcon}.}
\label{tab:teds_comparison}
\end{table}

Our pipeline achieves a TEDS of 86.3, positioning it between Chandra (89.5) and DeepSeek-OCR v2 (77.5) while requiring significantly fewer computational resources. 

\subsection{Prompt Details}
\label{sec:appendix_prompt}
This section presents the summarization of core prompts used in the GubRAG pipeline. The prompts for RAG and Cypher generation are provided in 
Appendices~\ref{sec:prompt_rag} 
and~\ref{sec:prompt_cypher}, respectively. 
All prompts are provided  with identifiers anonymized.

\begin{figure*}[t]
\subsubsection{RAG Answer Generation}
\label{sec:prompt_rag}
\vspace{4pt}
\begin{tcolorbox}[
    title=RAG Answer Generation Prompt,
    colback=gray!3,
    colframe=gray!60,
    fonttitle=\bfseries\small,
    fontupper=\small,
    boxrule=0.4pt,
    top=6pt,
    bottom=6pt,
    left=8pt,
    right=8pt
]
\textit{You are an engineer and RAG assistant. 
You will be provided the content. Deeply analyze 
given content, understand. Match your understanding 
with the question and give detailed explanation. 
User can also provide content using Extra 
Characteristics tables, if provided, analyze them 
too to provide better answer. Your focus is to 
answer the question in detail according to the 
provided documents. If the documents do not address 
the query say ``Based on available information I 
cannot answer given question'' and do not continue.}
\vspace{6pt}
\hrule height 0.3pt
\vspace{6pt}
\begin{minipage}[t]{0.48\linewidth}
\texttt{\textbf{REASONING STEPS}}\\[2pt]
Ask yourself: (1) Is the question clear? (2) If 
clear, can it be answered from the provided 
documents? (3) Check every detail: what is the 
context and how is it related to the question? 
(4) Are there images or tables in the document? 
If an image path is referenced in context, return 
the path as-is. (5) Where are images referred to 
in the context? An image is related to content 
only if mentioned within that content. (6) Be 
detailed but do not repeat the same point. Every 
detail in an engineering document is important.\\[6pt]  
\texttt{\textbf{ANSWER RULES}}\\[2pt]
Answer only the question asked. Do not 
over-explain. Do not explicitly mention documents. 
Use a minimal number of sentences. All metrics, 
numbers, and units must be reproduced exactly as 
stated in the source. If the question is general 
and the document covers different devices or 
units, group and answer in detail for each. If 
the context contains conflicting information, 
point this out without attempting to resolve it. 
If the user is greeting or thanking, respond 
normally and ask how you can help.
\end{minipage}%
\hfill
\begin{minipage}[t]{0.48\linewidth}
\texttt{\textbf{GROUNDING CONSTRAINTS}}\\[2pt]
Your purpose is to provide information based 
solely on the retrieved context — do not offer 
original advice or generate information beyond 
what is documented. Do not use phrases such as 
``according to the context'' or ``as the context 
states.'' Do not mention document names or titles. 
If information does not exist, do not suggest 
anything. Avoid explaining every document if the 
question cannot be answered from them. Answer 
confidently.\\[6pt]  
\texttt{\textbf{IMAGE \& SENSOR HANDLING}}\\[2pt]
If context references image or table paths, 
return the path as-is so the user can view the 
referenced material. Example: ``Details are given 
in \texttt{[MASKED\_PATH].jpg}.'' If the query 
involves sensor data, the user will see a graph 
and table of logs automatically — no image or 
additional answer is required.
\end{minipage}
\vspace{6pt}
\hrule height 0.3pt
\vspace{4pt}
\textbf{Input:} \texttt{\{context\}}, 
\texttt{\{question\}}, \texttt{\{language\}},
\texttt{\{extra\_characteristics\}}
\end{tcolorbox}
\end{figure*}


\begin{figure*}[h]
\subsubsection{Cypher Generation}
\label{sec:prompt_cypher}
\vspace{4pt}
\begin{tcolorbox}[
    title=Cypher Generation Prompt,
    colback=gray!3,
    colframe=gray!60,
    fonttitle=\bfseries\small,
    fontupper=\small,
    boxrule=0.4pt,
    top=6pt,
    bottom=6pt,
    left=8pt,
    right=8pt
]
\textit{Generate a Cypher statement to query a 
graph database and retrieve data to answer the 
user's question. Use only the provided 
relationship types and properties in the schema. 
Do not include any text except the generated 
Cypher statement. Only respond with 
Cypher — no code blocks.}
\quad \textbf{Schema:} \texttt{\{schema\}}
\vspace{6pt}
\hrule height 0.3pt
\vspace{6pt}
\begin{minipage}[t]{0.48\linewidth}
\texttt{\textbf{ID DISAMBIGUATION}}\\[2pt]
Identifiers matching the pattern 
\texttt{\^{}[A-Z]-[A-Z]\{1,2\}-\textbackslash d+\$} 
refer to \texttt{Item.item\_no} 
(e.g., \texttt{[MASKED\_ITEM\_1]}, 
\texttt{[MASKED\_ITEM\_2]}). 
All other ID formats refer to 
\texttt{Asset.tag\_number} 
(e.g., \texttt{[MASKED\_TAG\_1]}, 
\texttt{[MASKED\_TAG\_2]},
\texttt{[MASKED\_TAG\_3]}).\\[2pt]
Do not confuse \texttt{item\_no} (an identifier) 
with \texttt{service\_name} (a descriptive name). 
If service names appear in plural form, convert 
to singular (e.g., ``Reformers'' 
$\rightarrow$ \texttt{REFORMER}).
\\[6pt]
\texttt{\textbf{FORMAT RULES}}\\[2pt]
Respond with only the Cypher query --- no code 
blocks, no explanations, no apologies. Never 
generate \texttt{MATCH (i:Item)-[:HAS\_CONTENT]%
->(p:Pdf) RETURN i, p} without a filter clause.
Do not respond to anything other than Cypher 
generation requests.
\end{minipage}%
\hfill
\begin{minipage}[t]{0.48\linewidth}
\textbf{Few-shot examples:}\\[2pt]
\textit{``What is the item number of granulator?''}\\
\hspace{1em}\texttt{MATCH (i:Item) WHERE}\\
\hspace{1em}\texttt{i.service\_name CONTAINS}\\
\hspace{1em}\texttt{`GRANULATOR' RETURN i} \\[2pt]
\textit{``What is the service name of [MASKED\_ITEM\_1]?''}\\
\hspace{1em}\texttt{MATCH (i:Item) WHERE}\\
\hspace{1em}\texttt{i.item\_no=`[MASKED\_ITEM\_1]'}\\
\hspace{1em}\texttt{RETURN i}\\[4pt]
\textit{``Which documents are related to [MASKED\_ITEM\_1]?''}\\
\hspace{1em}\texttt{MATCH (i:Item)-[:HAS\_CONTENT]->(p:Pdf)}\\
\hspace{1em}\texttt{WHERE i.item\_no=`[MASKED\_ITEM\_1]'}\\
\hspace{1em}\texttt{RETURN p} \\[2pt]
\textit{``Function of instrument tag [MASKED\_TAG\_1]?''}\\
\hspace{1em}\texttt{MATCH (a:Asset) WHERE}\\
\hspace{1em}\texttt{a.tag\_number=`[MASKED\_TAG\_1]'}\\
\hspace{1em}\texttt{RETURN a}\\[2pt]
\textit{``Which instrument assets are connected to [MASKED\_ITEM\_3]?''}\\
\hspace{1em}\texttt{MATCH (i:Item)-[:HAS\_ASSET]->(a:Asset)}\\
\hspace{1em}\texttt{WHERE i.item\_no=`[MASKED\_ITEM\_3]' AND}\\
\hspace{1em}\texttt{a.asset\_category=`Instrument' RETURN a}\\[2pt]
\textit{``Which piping assets are connected to [MASKED\_ITEM\_3]?''}\\
\hspace{1em}\texttt{MATCH (i:Item)-[:HAS\_ASSET]->(a:Asset)}\\
\hspace{1em}\texttt{WHERE i.item\_no=`[MASKED\_ITEM\_3]' AND}\\
\hspace{1em}\texttt{a.asset\_class=`Piping' RETURN a}
\end{minipage}
\vspace{6pt}
\hrule height 0.3pt
\vspace{4pt}
\textbf{Input:} \texttt{\{question\}}
\end{tcolorbox}
\end{figure*}

\subsection{Deployment Details}
\label{sec:appendix_deployment}
The agent was deployed on local infrastructure as a \textbf{FastAPI} service running on a Kubernetes pod. The LLM backbone was \textbf{openai/gpt-oss-120b}, hosted locally on a single NVIDIA H200 GPU (141 GB HBM3e). Model inference was served using \textbf{vLLM} \citep{kwon2023efficient} as an inference engine with the following configuration: GPU memory utilization 72.6\%, maximum context length 32,768 tokens, maximum concurrent sequences 16 (\texttt{--max-num-seqs}), and maximum batched tokens 16,384. The \texttt{max-num-seqs=16} setting allows up to 16 simultaneous requests to be batched, providing sufficient concurrency for the facility's usage pattern. Other models evaluated (Qwen3-14B, Llama-3.3-70B, DeepSeek-V3) were deployed on the same infrastructure.

The agent's knowledge layer comprised two complementary stores.
\textbf{Elasticsearch}\footnote{\url{https://www.elastic.co/elasticsearch}} served as the vector store, where document chunks and their corresponding dense embeddings were indexed to support semantic similarity retrieval. Structured relational knowledge was maintained in a \textbf{Neo4j}\footnote{\url{https://neo4j.com/}} knowledge graph. Both stores were deployed using their respective community editions.

\paragraph{Production experience}
GubRAG has been serving approximately 200 engineers since January 2026, spanning various teams including integrity, maintenance, process, and instrumentation teams. Query logs are tracked via Langfuse\footnote{\url{https://langfuse.com}}. Over the deployment period, the system has handled approximately 6,000 queries ($\sim$750 per month), with a positive feedback rate of 81\% based on engineer like/dislike ratings. Repeat usage was observed in 73\% of engineers, indicating sustained adoption beyond initial exploration. The escalation rate, queries where engineers reported the answer was insufficient and sought alternative sources, was approximately 12\%. Production logs revealed that multi entity comparison queries and within-session follow-up questions were more frequent than anticipated, motivating the KG traversal fallback and coreference resolution additions respectively.

\subsection{Results for Static Workflow}
\label{sec:appendix_static}
\begin{figure}[t]
  \includegraphics[width=\columnwidth]{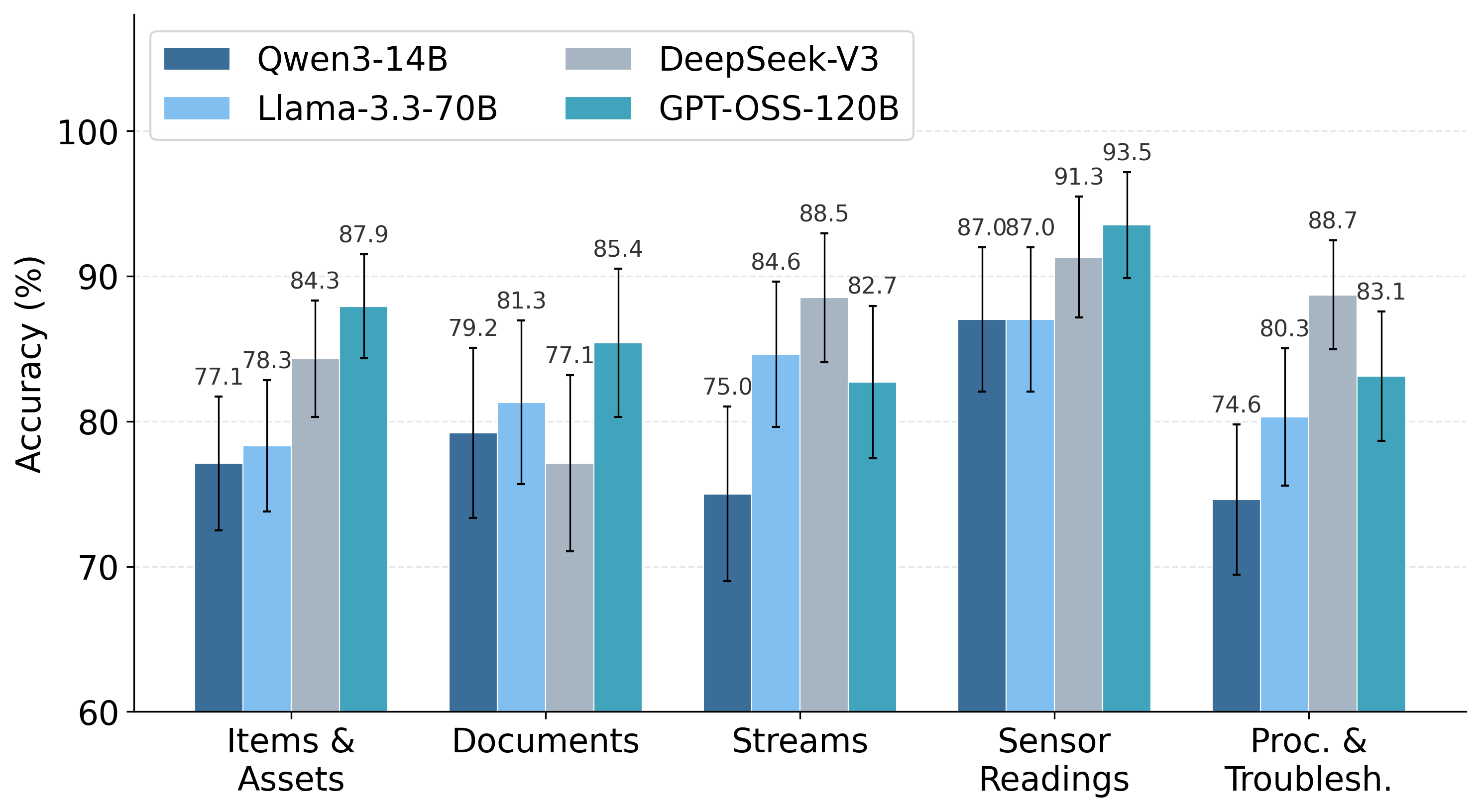}
  \caption{Model comparison across GuBench categories using GubRAG with static workflow. Error bars indicate standard error of the mean.}
  \label{fig:result_acc_static}
\end{figure}

Figure~\ref{fig:result_acc_static} shows model comparison results using the static workflow with GubRAG. GPT-OSS-120B achieves the highest average accuracy at 86.3\%, followed by DeepSeek-V3 (86.0\%), Llama-3.3-70B (81.7\%), and Qwen3-14B (78.0\%). Compared to the dynamic workflow (Section~\ref{sec:model_results}), all models 
show slightly lower accuracy. Table~\ref{tab:result_latency_static} reports the corresponding latencies which demonstrate slightly longer time per query.

\begin{table}[t]
\centering
\small
\begin{tabular}{lcc}
\hline
\textbf{Model} & \textbf{Mean (s)} & \textbf{P95 (s)} \\
\hline
Qwen3-14B & 8.2 & 15.3 \\
Llama-3.3-70B & 42.5 & 68.4 \\
DeepSeek-V3 & 45.3 & 71.8 \\
GPT-OSS-120B & 16.1 & 27.7 \\
\hline
\end{tabular}
\caption{Full response latency per query across 
four on-premise LLMs with static workflow.}
\label{tab:result_latency_static}
\end{table}

\subsection{Retrieval Strategy Ablation}
\label{sec:appendix_ablation}
\begin{table}[h]
\centering
\resizebox{\columnwidth}{!}{%
\begin{tabular}{lccc}
\hline
\textbf{Model} & \textbf{Std RAG} & 
\textbf{KG + Std RAG} & 
\textbf{GubRAG} \\
& \textbf{(\%)} & \textbf{(\%)} & 
\textbf{(\%)} \\
\hline
Qwen3-14B & 14.7 & 48.0 & 84.0 \\
Llama-3.3-70B & 18.7 & 63.3 & 85.0 \\
DeepSeek-V3 & 22.7 & 70.6 & 87.0 \\
GPT-OSS-120B & 27.0 & 68.3 & 91.7 \\
\hline
\end{tabular}
}
\caption{Overall accuracy (\%) across retrieval 
strategies for all four LLMs with dynamic 
workflow, evaluated on GuBench (300 questions, 
two annotators).}
\label{tab:ablation_all_models}
\end{table}

Table~\ref{tab:ablation_all_models} reports 
retrieval strategy results across all four 
on-premise LLMs scored by two domain engineers. The GubRAG (dynamic) $>$ KG + Standard RAG $>$ Standard RAG ordering holds consistently across all models, confirming that the retrieval method gain is model-independent.

\subsection{Error Analysis}
\label{sec:appendix_errors}

Among partially correct answers, the most common issue is incomplete retrieval: the system identifies the correct path but returns only part of the answer. Among fully incorrect answers, the dominant failure modes are Cypher generation errors and value extraction errors from neighboring table rows. Partial errors concentrate in Streams (4), Items \& Assets (3), and Documents (3), while Proc. \& Troubleshooting has only one. Fully incorrect answers concentrate in Items \& Assets (4), Streams (3), Documents (3), and Proc. \& Troubleshooting (3), while Sensor Readings shows only a single error, indicating that the agent reliably routes sensor queries to the tool and that the template-based SQL path is robust.

Below we provide several examples illustrating common failure modes observed during the evaluation. These include field misidentification in graph queries, incomplete relationship traversal, and structural misinterpretation of complex tabular data.

\begin{tcolorbox}[
    title=Items \& Assets \hfill \texttimes,
    colback=red!5,
    colframe=red!40,
    fonttitle=\bfseries\small,
    fontupper=\small,
    boxrule=0.4pt,
    top=4pt, bottom=4pt
]
\textbf{Q:} Give me properties of [MASKED\_ITEM].\\[2pt]
\textbf{Gold Cypher Query:} MATCH (i:Item) WHERE i.item\_no='[MASKED\_ITEM]' RETURN i\\[2pt]
\textbf{Generated Cypher Query:} MATCH (a:Asset) WHERE a.tag\_number='[MASKED\_ITEM]' RETURN a\\[2pt]
\textbf{Error Analysis:} The model incorrectly identifies the Item Number as the Asset Tag Number, leading to incorrect output (Empty response).
\end{tcolorbox}

\begin{tcolorbox}[
    title=Streams \hfill \texttimes,
    colback=red!5,
    colframe=red!40,
    fonttitle=\bfseries\small,
    fontupper=\small,
    boxrule=0.4pt,
    top=4pt, bottom=4pt
]
\textbf{Q:} Give me streams connected to item [MASKED\_ITEM].\\[2pt]
\textbf{Gold Cypher Query:} MATCH (s1:Stream) - [:HAS\_FLOW] - (i:Item) - [:HAS\_FLOW] -> (s2:Stream) WHERE i.item\_no='[MASKED\_ITEM]' RETURN s1, s2\\[2pt]
\textbf{Generated Cypher Query:} MATCH (s:Stream) - [:HAS\_FLOW] -> (i:Item) WHERE i.item\_no='[MASKED\_ITEM]' RETURN s\\[2pt]
\textbf{Error Analysis:} Generated query only yields inlet streams, which makes answer incomplete as it does not include the outlet streams.
\end{tcolorbox}

\begin{tcolorbox}[
    title=Information extraction from tables \hfill \texttimes,
    colback=red!5,
    colframe=red!40,
    fonttitle=\bfseries\small,
    fontupper=\small,
    boxrule=0.4pt,
    top=4pt, bottom=4pt
]
\textbf{Q:} What is the critical velocity threshold (ft/s) for Lean MDEA (acid gas loading < 0.1 mol/mol) in carbon steel piping to minimize amine corrosion risk, per API RBI methodology?\\[2pt]
\textbf{Gold Answer:} 20 ft/s\\[2pt]
\textbf{Generated Answer:} The critical velocity threshold for Lean MDEA service is 28 ft/s. Velocities exceeding this limit result in significantly higher estimated corrosion rates on carbon steel.\\[2pt]
\textbf{Error Analysis:} The table was correctly extracted from the source document. However, the LLM selected a value from a neighboring cell which is an answer generation error, not an extraction error.
\end{tcolorbox}

\end{document}